\documentclass{article}

\usepackage{microtype}
\usepackage{graphicx}
\usepackage{subcaption}
\usepackage{booktabs} 

\usepackage{hyperref}

\usepackage[preprint]{icml2027}
\makeatletter
\renewcommand{\printAffiliationsAndNotice}[1]{\global\icml@noticeprintedtrue%
  \stepcounter{@affiliationcounter}%
  {\let\thefootnote\relax\footnotetext{\hspace*{-\footnotesep}\ificmlshowauthors #1\fi%
      \forloop{@affilnum}{1}{\value{@affilnum} < \value{@affiliationcounter}}{
        \textsuperscript{\arabic{@affilnum}}\ifcsname @affilname\the@affilnum\endcsname%
          \csname @affilname\the@affilnum\endcsname%
        \else
          {\bf AUTHORERR: Missing \textbackslash{}icmlaffiliation.}
        \fi
      }.%
      \ifdefined\icmlcorrespondingauthor@text
         { }Correspondence to: \icmlcorrespondingauthor@text.
      \else
        {\bf AUTHORERR: Missing \textbackslash{}icmlcorrespondingauthor.}
      \fi
    }
  }
}
\makeatother

\usepackage{amsmath}
\usepackage{amssymb}
\usepackage{mathtools}
\usepackage{amsthm}

\usepackage[capitalize,noabbrev]{cleveref}

\usepackage{booktabs}
\usepackage{float}
\usepackage[table]{xcolor}
\usepackage[most]{tcolorbox}
\usepackage{fontawesome5}
\newtcblisting[auto counter,number within=section]{memspprompt}[2]{%
  enhanced,breakable,listing only,colback=black!2,colframe=black!45,
  fonttitle=\bfseries,title={Prompt~\thetcbcounter. #1},label={prompt:#2},
  listing options={basicstyle=\small\ttfamily,breaklines=true,columns=fullflexible,
    keepspaces=true,showstringspaces=false}}
\definecolor{memspbg}{RGB}{234,242,251}
\definecolor{gainc}{RGB}{46,125,50}
\newcommand{\up}[1]{\rlap{\textsubscript{\color{gainc}+#1}}}

\usepackage{makecell}
\usepackage{pifont}

\theoremstyle{plain}

\theoremstyle{definition}

\theoremstyle{remark}

\usepackage[textsize=tiny]{todonotes}

\icmltitlerunning{Memory Self-Play: Self-Evolving Memory Agents That Learn from Raw Conversations Alone}

\begin{document}

\twocolumn[
  \icmltitle{Memory Self-Play: Self-Evolving Memory Agents That Learn from Raw Conversations Alone}



  \icmlsetsymbol{equal}{*}
  \icmlsetsymbol{lead}{\dag}
  \icmlsetsymbol{corr}{\ddag}

  \begin{icmlauthorlist}
    \icmlauthor{Ahmed Bahloul}{equal,tum}
    \icmlauthor{Sikuan Yan}{equal,lead,lmu}
    \icmlauthor{Yilun Liu}{lmu}
    \icmlauthor{Zhengxi Lu}{zju}
    \icmlauthor{Yuqicheng Zhu}{stu}
    \icmlauthor{Boliang Liu}{tub}
    \icmlauthor{Yujun Wang}{lmu}
    \icmlauthor{Zefeng Wang}{lmu}
    \icmlauthor{Yanchen Liu}{mit}
    \icmlauthor{Volker Tresp}{lmu}
    \icmlauthor{Yunpu Ma}{corr,lmu,evox}
  \end{icmlauthorlist}

  \icmlaffiliation{tum}{Technical University of Munich}
  \icmlaffiliation{lmu}{LMU Munich \& Munich Center for Machine Learning}
  \icmlaffiliation{zju}{Zhejiang University}
  \icmlaffiliation{stu}{University of Stuttgart}
  \icmlaffiliation{tub}{Technical University of Berlin}
  \icmlaffiliation{mit}{Massachusetts Institute of Technology}
  \icmlaffiliation{evox}{EvoX Labs}

  \icmlcorrespondingauthor{Sikuan Yan}{\nolinkurl{s.yan@campus.lmu.de}}
  \icmlcorrespondingauthor{Yunpu Ma}{\nolinkurl{cognitive.yunpu@gmail.com}}

  \icmlkeywords{Machine Learning, ICML}

  \vskip 0.3in
]



\printAffiliationsAndNotice{\icmlEqualContribution\textsuperscript{\dag}Project lead \textsuperscript{\ddag}Corresponding author }

\begin{abstract}
  Memory is becoming a core capability of LLM agents: it enables LLM agents to record and recall past events and conversation details across many sessions that may span days, months, or years. Training models to manage such memory well remains a central challenge. Existing methods train with downstream question--answer (QA) pairs, which are typically annotated by humans or generated by a stronger teacher model, making them costly to scale. We introduce \textbf{Memory Self-Play (MemSP)}, which instead trains a self-evolving memory agent from raw multi-session conversations alone. To learn from raw conversations, one language model plays three roles: the writer manages a token-budgeted memory, the proposer reads the conversation and poses questions about it, and the solver answers these questions using only the memory curated by the writer. The three roles are trained jointly with reinforcement learning and rewarded by their effect on one another, so they co-evolve and push the agent's own frontier without external supervision. Experiments show that MemSP substantially improves memory agents across model sizes and families and transfers to benchmarks unseen during training. Code can be found at \href{https://github.com/ahmedehabb/memory-self-play}{\faGithub}.
\end{abstract}

\section{Introduction}
\label{sec:intro}

\begin{figure*}[t]
  \vskip 0.2in
  \begin{center}
    \centerline{\includegraphics[width=\textwidth]{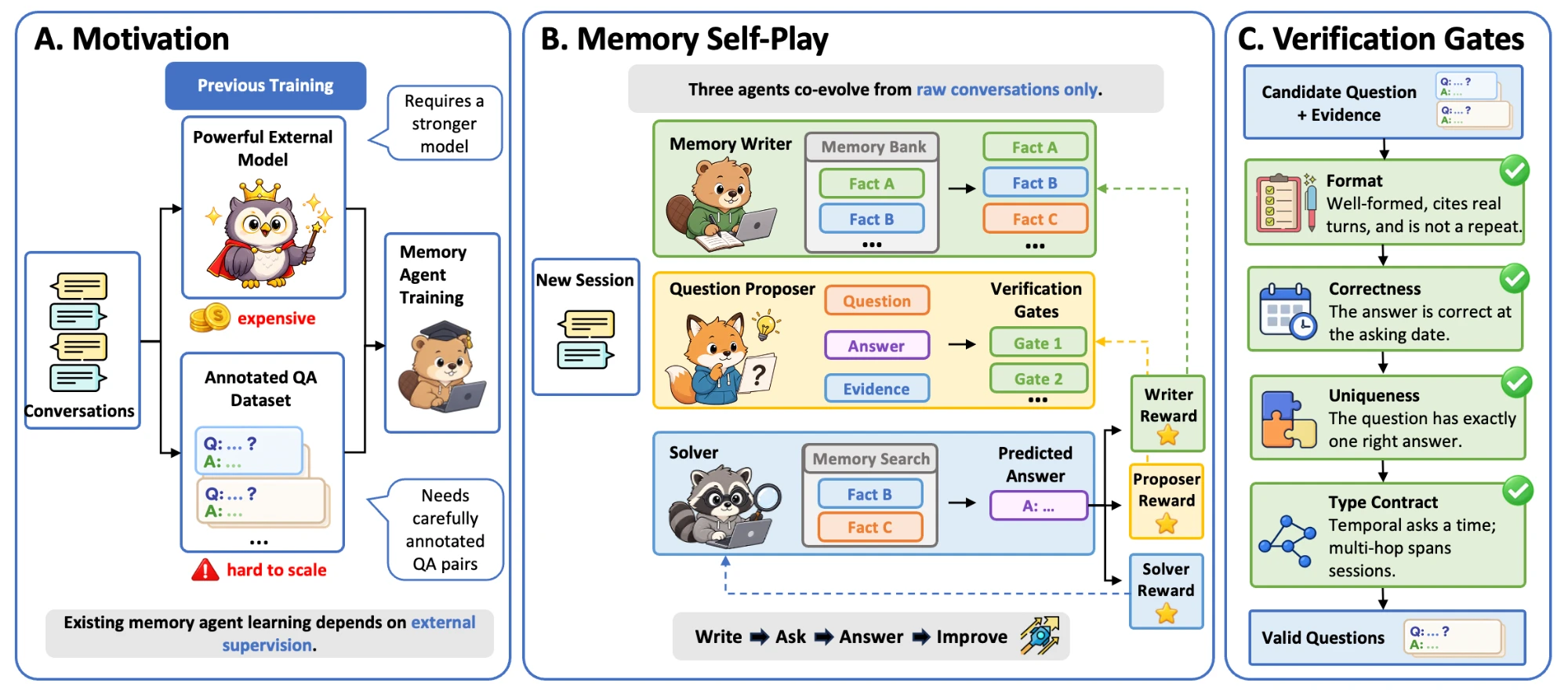}}
    \caption{
      Overview of Memory Self-Play. (A) Existing memory agents learn from external supervision: annotated QA datasets, which are hard to scale, or a stronger external model, which is expensive. (B) In MemSP, one model plays three roles that co-evolve from raw conversations alone. After each new session, the memory writer updates the memory bank, the question proposer poses a question with its answer and evidence, and the solver answers it by searching the memory. Each role is rewarded by its effect on the others. (C) Each candidate question must pass the verification gates of Section~\ref{sec:proposer} before it is used for training.
    }
    \label{fig:overview}
  \end{center}
  \vskip -0.2in
\end{figure*}

Memory has become a core component of LLM-based agents. Assistants that converse with a user over weeks, coding agents that work across sessions, and personal agents that act on a user's behalf must all decide what to keep from an ever-growing interaction history, how to revise it as facts change, and how to retrieve it when a later request depends on it~\citep{memgpt,mem0,locomo}. Simply extending the context window does not solve this problem: long histories are expensive to process, and models struggle to use information buried deep in long inputs~\citep{lost-middle}. There are two complementary ways to make agent memory better. One is to engineer a stronger memory \emph{harness}: storage formats, retrieval pipelines and update heuristics around a fixed model \citep{memos}. The other is to \emph{train} the model itself to perform memory operations well: deciding what to write, what to overwrite, and how to answer from what was stored. This paper takes the second route.

Reinforcement learning (RL) has recently emerged as a promising way to train memory agents. Memory-R1~\citep{memory-r1} uses reinforcement learning to train a memory manager that issues \textsc{Add}, \textsc{Update}, \textsc{Delete} and \textsc{Noop} operations, together with an answer agent that filters retrieved memories before answering. Mem-$\alpha$~\citep{mem-alpha} extends this to a structured memory with core, semantic and episodic components. Memory-R2~\citep{memory-r2} observes that the memory bank makes the environment non-stationary: once rollouts write different memories they no longer share the same state, so trajectory-level comparisons become unfair. It addresses this with local re-rollouts from shared memory states. Mem-T~\citep{mem-t} densifies the sparse end-of-episode reward by propagating outcomes through a tree of memory operations.
These methods share a common bottleneck: \emph{training data}. Each RL episode needs questions with verified answers about a specific conversation, and such data is scarce. Memory-R1 trains on 152 annotated QA pairs from LoCoMo, Memory-R2 on two annotated LoCoMo conversations, and Mem-$\alpha$ repurposes existing annotated QA datasets. To scale beyond this, recent work turns to stronger models and annotated data. 
MemBuilder~\citep{membuilder} trains with RL on 12k session-level questions written by Claude Opus~4.5, and Hy-Memory~\citep{hunyuan-memory} constructs over 230k questions for RL.
The trend is clear: progress depends on either \emph{human-annotated QA datasets}, which are costly to build for every conversation and domain, or on \emph{a stronger external model} acting as data generator, which is expensive and caps the learner at the teacher's ability. Neither scales with the amount of interaction data that agents actually encounter.

Raw conversations, in contrast, are abundant: users and agents produce them continuously. If a memory agent could learn directly from raw conversations, without annotated questions and without a stronger teacher, data would no longer be the bottleneck. The obstacle is that a raw conversation contains no questions, no answers and no rewards. Yet the conversation itself contains the answers to questions about it. A model that reads the full conversation can pose questions whose answers are grounded in specific turns, while a model that has access only to its own compressed memory must recover those answers. The gap between the two is exactly what a good memory must close, and it yields verifiable rewards with no external supervision. Inspired by self-play in games~\citep{silver2017masteringchessshogiselfplay} and its recent use for training search agents~\citep{search-self-play}, we turn this asymmetry into a self-play game.

We propose \textbf{Memory Self-Play} (MemSP; Figure~\ref{fig:overview}), a framework in which a single LLM plays three roles that co-evolve from raw multi-session conversations alone. As each new session arrives, the \emph{memory writer} updates a token-budgeted memory with \textsc{Add}, \textsc{Update} and \textsc{Delete} operations. The \emph{question proposer} reads the raw session together with retrieved history and writes a question, its answer and the supporting turns. The \emph{solver} answers the question using only searches over the memory curated by the writer. The same model checks each proposed question against the raw conversation before it is used for training. The three roles are rewarded by their effect on one another. The solver is rewarded for correct answers, as judged by the same model against the proposer's reference answer. The writer is rewarded for the improvement in solver accuracy its edits produce on questions about the session it wrote, under the memory budget. The proposer is rewarded for valid questions that the same solver answers more reliably with some memory branches than with others. Such questions lie at the frontier of what the current memory supports, so the training signal moves with the agent as it improves. All roles share one set of parameters, so every training signal comes from the model itself and the memory agent is self-evolving. We use group-relative updates for the writer and solver and REINFORCE++~\citep{reinforce++} for the proposer.

Our contributions are as follows:
\begin{itemize}
    \item We identify training data as the bottleneck of RL for memory agents and show that raw conversations alone suffice: the information asymmetry between the full conversation and the agent's own memory yields verifiable rewards without annotated questions or a stronger teacher.
    \item We introduce Memory Self-Play, a self-evolving framework in which one LLM co-evolves as memory writer, question proposer and solver. The proposer is rewarded for questions whose answers depend on what the writer stored, and the writer is credited with the solver's gain under a token budget.
    \item On held-out LoCoMo conversations~\citep{locomo}, MemSP improves token-level F1 from 29.98 to 53.15 for Qwen3-4B and from 42.11 to 54.75 for Qwen3-8B, and also improves four other backbones. Trained only on LoCoMo dialogue, Qwen3-4B improves zero-shot on three other memory benchmarks, and ablations show that each role and reward component contributes.
\end{itemize}

\section{Related Work}

\subsection{Memory for LLM Agents}
Memory lets an agent keep information beyond a single context window. Early systems manage memory through prompting and hand-designed rules. MemGPT~\citep{memgpt} pages information between the context window and external storage through function calls. MemoryBank~\citep{memorybank} stores summaries and updates them with a forgetting curve. A-MEM~\citep{a-mem} organizes memories as linked notes, and Mem0~\citep{mem0} prompts an LLM to extract facts and choose among \textsc{Add}, \textsc{Update}, \textsc{Delete}, and \textsc{Noop}. PyraVid~\citep{yan2026pyravidhierarchicalmultimodalmemory} extends such memory to long videos with a hierarchical multimodal structure. None of these systems trains its memory policy on the downstream task. More recent work trains memory with reinforcement learning. MEM1~\citep{mem1} and MemAgent~\citep{memagent} learn to overwrite a compact memory while reading. Both use outcome rewards on QA instances assembled from human-labeled datasets such as HotpotQA. Memory-R1, Memory-R2, Mem-$\alpha$, Mem-T, MemBuilder and Hy-Memory, discussed in Section~\ref{sec:intro}, follow the same recipe. MemSP removes this dependency: the same policy proposes the training questions from raw conversations.

\subsection{Self-Play for Agent Self-Improvement}
Self-play lets a model improve on data that it generates for itself. SPIRAL~\citep{spiral} plays zero-sum language games against itself. Most other methods use two roles from one model: a proposer that poses tasks and a solver that answers them. The tasks are grounded in a fixed external source: a Python executor in Absolute Zero~\citep{absolutezero}, corpus documents hidden from the reasoner in SPICE~\citep{spice}, a search engine in Search Self-Play~\citep{search-self-play}, and tool environments for Self-Challenging agents~\citep{selfchallenging}. R-Zero~\citep{rzero} relies on majority-vote pseudo-labels instead. The proposer is rewarded for tasks of intermediate difficulty~\citep{absolutezero,rzero,spice} or for solver failure~\citep{search-self-play}. SPELL~\citep{spell} and MAE~\citep{mae} add a third role that verifies or judges answers. MemSP also uses three roles, but its third role is a writer whose output is the solver's environment. The proposer reads the raw sessions, while the solver answers only from the memory that the writer built. In prior work, by contrast, the environment is fixed, and any state kept across steps is a buffer of past tasks~\citep{absolutezero,search-self-play,mae,spell}. This coupling makes MemSP harder to train than prior self-play. The writer receives no immediate reward, its writes pay off only when later questions are asked, and the questions themselves change as the memory changes. To give the writer a usable signal, MemSP rewards the proposer for questions whose solve rate varies across alternative memories written from the same sessions, rather than for difficulty alone.

\section{Methodology}

We consider a conversation given as a stream of sessions $\mathcal{C} = (S_1, \dots, S_T)$, where each session is a sequence of timestamped turns. An agent reads the sessions in order and, after each session $S_t$, maintains a memory $M_t$: a set of natural-language entries under a token budget. After the last session, the agent is asked a series of questions whose answers depend on information in the conversation. It answers them using only its final memory $M_T$, accessed through a search tool, without access to the raw sessions. Training and evaluation differ in what supervision is available. The memory agent is evaluated on human-annotated questions about held-out conversations, as in standard memory benchmarks. During training, it receives only raw conversations, without any question--answer pairs.

\subsection{Self-Play Loop}
\label{sec:loop}
The memory agent consists of two roles: a \emph{writer} that maintains the memory and a \emph{solver} that answers questions from it. Raw conversations, however, contain no questions that could test what the writer has stored. MemSP therefore adds a third role, a question \emph{proposer}, that asks questions grounded in the sessions. All three roles are played by a single policy $\pi_\theta$, distinguished only by their prompts, and are trained in a self-play loop where each role supplies the training signal of the others: the writer builds the memory that the solver answers from, the proposer's questions test that memory, and the solver's answers score both the memory and the questions.

Algorithm~\ref{alg:memsp} summarizes one training episode. It starts from a memory $M_s$ that the policy has already written for the first $s$ sessions of a conversation and continues for the next $H$ sessions. From this shared memory, the writer samples $K$ alternative memory operations for the first new session, and each resulting branch continues independently through the remaining sessions, giving $K$ memory branches $M_t^{(1)}, \dots, M_t^{(K)}$. After each session, the proposer reads it, together with earlier turns $\tilde{S}_{<t}$ retrieved for multi-hop questions, and generates questions; those that pass a set of gates are posed to the solver on every branch. The solver sees only the memory, never the sessions, so its failures can reveal information that the writer did not keep. The solver's scores then define the rewards of all three roles. The roles share $\theta$ and are updated in sequence within each step. Each role maximizes the same clipped policy-gradient objective on its own samples,
\begin{equation}
\begin{split}
    \mathcal{J}(\theta) = {} & \mathbb{E}\Big[ \frac{1}{|o|} \sum_{i=1}^{|o|} \min\big( \rho_i \hat{A},\, \mathrm{clip}(\rho_i, 1-\epsilon, 1+\epsilon)\, \hat{A} \big) \Big] \\
    & - \beta_{\mathrm{KL}}\, \mathbb{D}_{\mathrm{KL}}\big(\pi_\theta \,\|\, \pi_{\mathrm{ref}}\big),
\end{split}
    \label{eq:objective}
\end{equation}
where $o$ is a sampled output, $\rho_i = \pi_\theta(o_i \mid x, o_{<i}) / \pi_{\theta_{\mathrm{old}}}(o_i \mid x, o_{<i})$ is the token-level probability ratio, $\pi_{\mathrm{ref}}$ is the initial policy, and $\beta_{\mathrm{KL}}$ is the KL coefficient. The roles differ only in how the advantage $\hat{A}$ is estimated, which we describe with each role.

\begin{algorithm}[t]
\caption{One MemSP training episode}
\label{alg:memsp}
\begin{algorithmic}[1]
\REQUIRE policy $\pi_\theta$, memory $M_s$ of sessions $S_{1:s}$, next sessions $S_{s+1:s+H}$, branches $K$, answers $n$
\STATE $M_s^{(k)} \gets M_s$ for $k = 1, \dots, K$
\FOR{$t = s+1, \dots, s+H$}
    \FOR{$k = 1, \dots, K$}
        \STATE Writer: $a_t^{(k)} \sim \pi_\theta(\cdot \mid \textsc{W}, M_{t-1}^{(k)}, S_t)$; apply it under budget $B_t$ to get $M_t^{(k)}$
    \ENDFOR
    \STATE Proposer: for each type $\tau$, sample $(q, a^\star, E_q) \sim \pi_\theta(\cdot \mid \textsc{P}, \tau, S_t, \tilde{S}_{<t})$
\ENDFOR
\STATE Proposer: add questions about earlier sessions $S_{1:s}$
\STATE Gates: keep the valid questions $\mathcal{Q}$ (Section~\ref{sec:proposer})
\FOR{each $q \in \mathcal{Q}$ and $k = 1, \dots, K$}
    \STATE Solver: sample $n$ answers $\hat{a} \sim \pi_\theta(\cdot \mid \textsc{S}, q, M^{(k)})$ from the memory of branch $k$; judge each against $a^\star$
\ENDFOR
\STATE Rewards: $r_S$ (Eq.~\ref{eq:solver}), $r_P$ from $d(q)$ (Eqs.~\ref{eq:difficulty}, \ref{eq:proposer}), $r_W$ (Eq.~\ref{eq:writer})
\STATE Advantages: $\hat{A}_S$ over the $n$ answers; $\hat{A}_P$ by type; $\hat{A}_W$ over the $K$ branches
\STATE Update $\theta$ with Eq.~\ref{eq:objective} for the solver, the proposer, and the writer in turn
\end{algorithmic}
\end{algorithm}

\subsection{Memory Writer}
\label{sec:writer}
The memory writer maintains the agent's memory as the conversation unfolds. After each session $S_t$, it reads the current memory $M_{t-1}$ together with $S_t$ and emits a memory operation $a_t$, a list of edits: \textsc{Add} a new entry, \textsc{Update} an existing entry, or \textsc{Delete} one. Applying these edits yields the new memory $M_t$. Each \textsc{Add} or \textsc{Update} cites its sources: turns of $S_t$ that support it, or the ids of existing entries whose content it carries over. A cited entry passes its original turns and dates on to the new text, so the writer can merge or shorten old entries even when $S_t$ does not mention them.

The writer receives no immediate reward. Following prior work on RL-trained memory~\citep{memory-r1,memory-r2}, we derive its reward from the downstream task: whether the solver can answer questions that depend on what the writer stored. A memory operation mainly affects the questions about its own session and about the entries it edits. The reward is computed separately on each branch. For a memory operation $a_t$ on a given branch, we measure its gain on these questions,
\begin{equation}
    g_t = \sum_{q \in \mathcal{Q}_t} \big[ v_q(M_t) - v_q(M_{t-1}) \big] ,
\end{equation}
where $\mathcal{Q}_t$ contains the questions whose evidence lies in $S_t$, together with questions about older entries that $a_t$ edits, and $v_q(M)$ is the solver's success rate on $q$ given memory $M$. Before its evidence session, a question cannot be answered, so $v_q(M_{t-1}) = 0$ when the evidence of $q$ lies in $S_t$; if the evidence spans several sessions, the gain is shared equally among their memory operations. When no later operation edits an entry cited for $q$, $v_q(M_t)$ is measured on the final memory bank, so most questions need no extra solver calls. Otherwise, the solver is probed on the intermediate memories before and after each edit. A memory operation that frees budget, for example by a \textsc{Delete}, pays off only through the gains of later operations, so we credit $a_t$ with a discounted share of them. We also charge the budget the operation consumes. The writer reward is
\begin{equation}
    r_W(a_t) = \sum_{j \ge 0} \gamma^{j} \, g_{t+j} \;-\; \lambda \, |\mathcal{Q}_t| \, \frac{\Delta_t}{A_t} ,
    \label{eq:writer}
\end{equation}
where $A_t = B_t - B_{t-1}$ is the allowance that $S_t$ adds to the memory budget $B_t = b_0 + \lceil \beta \cdot |S_{1:t}| \rceil$, which grows with the number of tokens $|S_{1:t}|$ read so far, and
\begin{equation}
    \Delta_t = \max\Big(0,\; \big[|M_t| - f B_t\big]_+ - \big[|M_{t-1}| - f B_t\big]_+\Big)
    \label{eq:size-cost}
\end{equation}
is the number of tokens the operation adds above a free-fill threshold $f B_t$, with $[x]_+ = \max(x, 0)$. The second term of Eq.~\ref{eq:writer} charges each question up to $\lambda$ when the operation uses its full allowance, which discourages verbatim copying. Memory below the threshold is free, so the writer can store core facts before compression pressure applies. The outer maximum gives no refund to an operation that shrinks memory, so deleting and re-adding entries cannot earn reward. A memory operation that would make $|M_t|$ exceed $B_t$ is invalid: it is not applied and receives a fixed penalty instead of $r_W$. The writer is updated with GRPO~\citep{grpo}. Because all branches start from the same memory and read the same sessions, the memory operations of all branches at session $t$ form a group $\mathcal{G}_t$. The branches' memories diverge after the first session, but each reward measures the gain an operation adds to its own branch, not the branch's final score. Each reward is normalized within $\mathcal{G}_t$:
\begin{equation}
    \hat{A}_W = \frac{r_W - \mathrm{mean}\,\mathcal{G}_t}{\mathrm{std}\,\mathcal{G}_t} .
    \label{eq:grpo}
\end{equation}

\begin{table*}[t]
  \caption{
    Main results of Memory Self-Play (MemSP) on LoCoMo.
    We report token-level F1 across four question categories
    and overall performance.
    We evaluate MemSP across model scales, model families,
    memory frameworks, and memory budgets.
    The better result within each baseline and +MemSP pair
    is highlighted in \textbf{bold}, and subscripts give the
    improvement over the baseline.
  }
  \label{tab:memsp_main}
  \begin{center}
    \begin{small}
      \begin{sc}
        \setlength{\tabcolsep}{9pt}
        \begin{tabular}{lccccc}
          \toprule
          \textbf{Model / Method}
          & \textbf{Multi-hop}
          & \textbf{Open Domain}
          & \textbf{Single Hop}
          & \textbf{Temporal}
          & \textbf{Overall} \\
          \midrule

          \multicolumn{6}{c}{\emph{Scaling Across Model Sizes}} \\
          Qwen3-4B
          & 25.86 & 15.87 & 31.38 & 33.64 & 29.98 \\
          \rowcolor{memspbg}
          \quad + MemSP
          & \textbf{40.07}\up{14.21}
          & \textbf{26.88}\up{11.01}
          & \textbf{58.68}\up{27.30}
          & \textbf{56.59}\up{22.95}
          & \textbf{53.15}\up{23.17} \\
          Qwen3-8B
          & 36.81 & 22.44 & 44.95 & 44.40 & 42.11 \\
          \rowcolor{memspbg}
          \quad + MemSP
          & \textbf{46.51}\up{9.70}
          & \textbf{27.67}\up{5.23}
          & \textbf{57.51}\up{12.56}
          & \textbf{61.85}\up{17.45}
          & \textbf{54.75}\up{12.64} \\

          \midrule
          \multicolumn{6}{c}{\emph{Generalization Across Model Families}} \\
          Gemma-3-4B-it
          & 6.16 & 8.45 & 4.66 & 4.51 & 5.11 \\
          \rowcolor{memspbg}
          \quad + MemSP
          & \textbf{31.13}\up{24.97} & \textbf{14.85}\up{6.40} & \textbf{29.87}\up{25.21} & \textbf{35.46}\up{30.95} & \textbf{30.37}\up{25.26} \\
          SmolLM3-3B
          & 6.08 & 6.90 & 7.32 & 13.88 & 8.42 \\
          \rowcolor{memspbg}
          \quad + MemSP
          & \textbf{21.56}\up{15.48} & \textbf{12.71}\up{5.81} & \textbf{25.06}\up{17.74} & \textbf{33.50}\up{19.62} & \textbf{25.46}\up{17.04} \\
          Llama-3.2-3B-Instruct
          & 7.66 & 15.45 & 6.62 & 9.94 & 7.99 \\
          \rowcolor{memspbg}
          \quad + MemSP
          & \textbf{10.62}\up{2.96} & \textbf{16.31}\up{0.86} & \textbf{10.44}\up{3.82} & \textbf{13.73}\up{3.79} & \textbf{11.49}\up{3.50} \\
          Llama-3.1-8B-Instruct
          & 26.94 & 14.30 & 33.91 & 21.45 & 29.01 \\
          \rowcolor{memspbg}
          \quad + MemSP
          & \textbf{34.73}\up{7.79} & \textbf{22.84}\up{8.54} & \textbf{46.38}\up{12.47} & \textbf{29.44}\up{7.99} & \textbf{39.51}\up{10.50} \\

          \midrule
          \multicolumn{6}{c}{\emph{Transfer Across Memory Frameworks}} \\
          Mem0 (Qwen3-8B)
          & 27.13 & 15.59 & \textbf{40.01} & 39.36 & 36.21 \\
          \rowcolor{memspbg}
          \quad + MemSP
          & \textbf{29.07}\up{1.94} & \textbf{16.40}\up{0.81} & 39.35\rlap{\textsubscript{$-0.66$}} & \textbf{41.37}\up{2.01} & \textbf{36.64}\up{0.43} \\
          A-MEM (Qwen3-8B)
          & 28.23 & 19.73 & 43.06 & 35.33 & 37.53 \\
          \rowcolor{memspbg}
          \quad + MemSP
          & \textbf{30.88}\up{2.65} & \textbf{23.78}\up{4.05} & \textbf{46.08}\up{3.02} & \textbf{38.79}\up{3.46} & \textbf{40.63}\up{3.10} \\

          \midrule
          \multicolumn{6}{c}{\emph{Performance Across Different Memory Budgets}} \\
          
          Qwen3-8B (Budget = 0.18)
          & 38.15 & \textbf{23.36} & 42.18 & 39.99 & 39.94 \\
          \rowcolor{memspbg}
          \quad + MemSP
          & \textbf{42.85}\up{4.70}
          & 23.22\rlap{\textsubscript{$-0.14$}}
          & \textbf{52.39}\up{10.21}
          & \textbf{53.73}\up{13.74}
          & \textbf{49.31}\up{9.37} \\
          Qwen3-8B (Budget = 0.25)
          & 39.68 & 19.55 & 43.87 & 43.05 & 41.57 \\
          \rowcolor{memspbg}
          \quad + MemSP
          & \textbf{42.91}\up{3.23}
          & \textbf{28.39}\up{8.84}
          & \textbf{55.96}\up{12.09}
          & \textbf{60.51}\up{17.46}
          & \textbf{53.01}\up{11.44} \\
          Qwen3-8B (Budget = 0.40)
          & 36.81 & 22.44 & 44.95 & 44.40 & 42.11 \\
          \rowcolor{memspbg}
          \quad + MemSP
          & \textbf{46.51}\up{9.70}
          & \textbf{27.67}\up{5.23}
          & \textbf{57.51}\up{12.56}
          & \textbf{61.85}\up{17.45}
          & \textbf{54.75}\up{12.64} \\

          \bottomrule
        \end{tabular}
      \end{sc}
    \end{small}
  \end{center}
  \vskip -0.1in
\end{table*}

\subsection{Question Proposer}
\label{sec:proposer}
The question proposer generates questions for training from the raw sessions. For each question $q$, it also produces a reference answer $a^\star$ and the evidence turns $E_q$ that support it. Each proposer call specifies a question type, and every step generates roughly equal numbers of single-hop, multi-hop, and temporal questions. We leave open-domain questions out of training generation because they can require outside knowledge or subjective judgments that the verifier cannot check against the conversation alone.

A self-proposed question is useful only if its reference answer is correct and unambiguous. Each candidate is checked by rules and by the policy $\pi_\theta$ itself, not by an external judge. (1) \emph{Format}: the output parses, every cited turn exists, and the question names no internal turn id or undated relative time. (2) \emph{Correctness}: given the turns the proposer saw, the policy judges whether $a^\star$ is correct at the asking date. (3) \emph{Uniqueness}: searching the whole conversation, the policy confirms that $q$ has exactly one correct answer. (4) \emph{Deduplication}: the question does not repeat another question about the same conversation. (5) \emph{Type contract}: a temporal question asks for a time and is not answered with a relative expression; a multi-hop question cites at least two sessions, and every item of a list answer must be supported by a cited turn. (6) \emph{Cross-check}: for a multi-hop question, a separate call of the policy, which reuses the solver prompt but searches the raw conversation instead of a memory, answers $q$ without seeing $a^\star$ (Appendix~\ref{app:prompt-verification}); if its answers disagree with $a^\star$, the policy adjudicates and keeps the question only if $a^\star$ is right. If a single cited session suffices to answer the question, it is kept as single-hop data but earns no proposer reward. A question that fails any gate receives no reward.

Among valid questions, prior self-play rewards those of intermediate difficulty, which the solver answers correctly about half of the time~\citep{absolutezero,rzero,spice}. Our goal is different: we want questions that the solver answers correctly with the memories of some branches but not with those of others. Such a question shows which memory operations are good and which are not. However, rewarding the solver's accuracy alone is not sufficient, because an intermediate accuracy may reflect an unstable solver rather than a difference between memories. We therefore let the solver answer each question $n$ times with the memory of every branch, and measure how much its success rate varies across branches beyond what the solver's own instability explains. This gives the between-branch difficulty of $q$,
\begin{equation}
    d(q) = \mathrm{clip}_{[0,1]}\Big( 4 \Big[ \mathrm{Var}_k\big(m_k\big) - \tfrac{K-1}{K^2} \sum_{k} \tfrac{m_k(1-m_k)}{n-1} \Big] \Big),
    \label{eq:difficulty}
\end{equation}
where $m_k$ is the solver's success rate over its $n$ answers to $q$ given the memory of branch $k$. The first term is the population variance of these success rates across the $K$ branches. It is large when the memory banks created in some branches support the answer and those created in others do not. The variance alone, however, is not enough. Each success rate is estimated from only $n$ answers, so the rates differ by chance even when the memories of all branches are equally good, and the variance would then reward noise. The second term subtracts the part expected from chance alone: $m_k(1-m_k)/(n-1)$ is an unbiased estimate of the sampling variance of $m_k$, and this noise inflates the population variance across branches by $\tfrac{K-1}{K^2}$ times the summed sampling variances, so the bracket is an unbiased estimate of the variance of the true success rates across branches. The factor $4$ scales the result to $[0,1]$: $d(q)=1$ when half of the memories always lead to a correct answer and the other half never do, and the bracket is zero in expectation when all memories perform alike. A valid question receives the proposer reward
\begin{equation}
    r_P(q) = \alpha + (1-\alpha)\, d(q),
    \label{eq:proposer}
\end{equation}
where the floor $\alpha$ keeps valid questions preferred over invalid ones even when no memory is better than another.

The proposer is updated with REINFORCE++ with a group baseline~\citep{reinforce++}, with rewards normalized separately for each question type. Multi-hop questions are harder, so their rewards are lower and vary less; with a shared baseline and scale they would receive negative advantages merely for their type. We therefore group questions of type $\tau$ proposed for conversation $c$ into $\mathcal{G}_{c,\tau}$, center each reward within its group, and scale it by the standard deviation $\sigma_{\tau}$ of the type-$\tau$ rewards across the batch:
\begin{equation}
    \hat{A}_P = \frac{r_P - \mathrm{mean}\,\mathcal{G}_{c,\tau}}{\sigma_{\tau}} .
\end{equation}

\subsection{Solver}
\label{sec:solver}
The solver receives a question and answers it using the final memory bank of one branch; it never sees the raw sessions. Each answer $\hat{a}$ is graded by $\pi_\theta$ itself acting as an LLM judge, which compares it with $a^\star$ and labels it correct, partial or incorrect (Prompt~\ref{prompt:judge}); only a correct label earns reward:
\begin{equation}
    r_S(\hat{a}) = \mathrm{Judge}_{\pi_\theta}(q, \hat{a}, a^\star) \in \{0, 1\} ,
    \label{eq:solver}
\end{equation}
decided by majority vote over several judge calls; answers without a clear majority are excluded from training. When the reference answer is a list of several items, a rejected answer instead receives its token-level F1 against $a^\star$, so $r_S \in [0,1]$ and an answer that gets some of the items right still earns partial credit. The solver is also updated with GRPO. The $n$ answers to question $q$ on the same branch form a group $\mathcal{G}_q$, and $\hat{A}_S$ is computed within it as in Eq.~\ref{eq:grpo}.

\section{Experiments}

\label{sec:experimental-setup}

\paragraph{Benchmarks.}
We use four long-term conversational memory benchmarks: LoCoMo~\citep{locomo}, MSC-Self-Instruct~\citep{memgpt,xu2021goldfishmemorylongtermopendomain}, LongMemEval~\citep{wu2025longmemeval} and MemBench~\citep{tan2025membenchcomprehensiveevaluationmemory}.
Training uses only raw dialogue: we discard all questions, answers and evidence annotations, since MemSP generates its own questions and reference answers.
By default, the training data are 27 LoCoMo conversations: two from the released benchmark and 25 from the LoCoMo authors' initial release that are not part of the public benchmark, used as raw dialogue only. In corpus-swap experiments, we instead train on raw MSC-Self-Instruct or LongMemEval dialogue.
We hold out two released LoCoMo conversations, whose annotated questions are used only for checkpoint selection, and test on 973 human-annotated questions from six other LoCoMo conversations; on the other three benchmarks we use their human-annotated questions.
A benchmark is in-distribution (ID) for a checkpoint if that checkpoint was trained on its dialogue, and out-of-distribution (OOD) otherwise; the default LoCoMo-trained checkpoints are thus evaluated zero-shot on the other three.

\paragraph{Baselines and metrics.}
We train six open-source backbones from four model families: Qwen3-4B and Qwen3-8B~\citep{qwen3}, Gemma-3-4B-it~\citep{gemma3}, SmolLM3-3B~\citep{smollm3}, Llama-3.2-3B-Instruct and Llama-3.1-8B-Instruct~\citep{llama3}.
For each backbone, the main baseline is the untrained model running the same session-by-session memory pipeline as MemSP, so that any difference comes from training alone.
To test whether the gains depend on our pipeline, we also place the base and MemSP checkpoints into two existing memory frameworks, Mem0~\citep{mem0} and A-MEM~\citep{a-mem}, keeping their native memory routines unchanged.
We further compare with training-free memory methods, RAG~\citep{rag}, A-MEM, Mem0 and MemoryOS~\citep{memoryos}, and with RL-trained methods, MEM1~\citep{mem1}, MemAgent~\citep{memagent}, Memory-R1~\citep{memory-r1} and Memory-R2~\citep{memory-r2}, all of which train on annotated questions.
Following prior work~\citep{locomo,memory-r1}, our main metric is token-level F1 against the human-annotated answers, reported overall and by question category (single-hop, multi-hop, temporal and open-domain); we additionally report BLEU-1 and LLM-as-a-Judge accuracy, following the protocol of Memory-R2 (Prompt~\ref{prompt:evaljudge}), when comparing with these baselines.

\paragraph{Implementation.}
In the main LoCoMo setting, we retrieve up to 36 entries per search with BGE-large-en-v1.5~\citep{bge_embedding} and set the memory budget fraction to $\beta = 0.40$; other budgets are stated where used. Split, checkpoint and training details are in Appendix~\ref{app:reproducibility}, and prompts are in Appendix~\ref{app:prompts}.

\subsection{Main Results}
\label{sec:main-results}
\begin{table}[t]
  \caption{
    Comparison with other memory methods on LoCoMo. We report
    token-level F1, BLEU-1 (B1) and LLM-as-a-Judge accuracy (J; Prompt~\ref{prompt:evaljudge}); the best result per column is in \textbf{bold}.
    Baseline results are taken from Memory-R2~\citep{memory-r2}.
  }
  \label{tab:baselines}
  \centering
  \small
  \begin{tabular}{lccc}
    \toprule
    \textbf{Method} & \textbf{F1} & \textbf{B1} & \textbf{J} \\
    \midrule
    \multicolumn{4}{l}{\emph{Training-free methods}} \\
    RAG~\citep{rag}             &  8.97 &  7.27 & 12.17 \\
    A-MEM~\citep{a-mem}         & 26.08 & 21.78 & 40.78 \\
    Mem0~\citep{mem0}           & 30.61 & 23.55 & 53.30 \\
    MemoryOS~\citep{memoryos}   & 34.64 & 29.36 & 51.26 \\
    \midrule
    \multicolumn{4}{l}{\emph{Trained methods}} \\
    MEM1~\citep{mem1}           & 26.55 & 21.38 & 50.78 \\
    MemAgent~\citep{memagent}   & 40.72 & 33.36 & 71.52 \\
    Memory-R1~\citep{memory-r1} & 43.14 & 36.44 & 61.51 \\
    Memory-R2~\citep{memory-r2} & 50.60 & 44.01 & \textbf{80.99} \\
    \midrule
    \rowcolor{memspbg}
    MemSP (Qwen3-4B, ours)      & 53.15 & 48.12 & 78.01 \\
    \rowcolor{memspbg}
    MemSP (Qwen3-8B, ours)      & \textbf{54.75} & \textbf{49.72} & 78.11 \\
    \bottomrule
  \end{tabular}
\end{table}

Table~\ref{tab:memsp_main} evaluates MemSP across model sizes, model families, memory frameworks and memory budgets. In every setting of the table, MemSP improves overall LoCoMo F1 over the untrained backbone, by up to 25.26 points, while training only on raw dialogue. These gains show that self-play supervision is a general recipe for training memory agents.

\paragraph{Model size.}
On Qwen3-4B, MemSP raises overall F1 from 29.98 to 53.15, and single-hop questions improve the most, by 27.30 points. On Qwen3-8B, it raises F1 from 42.11 to 54.75, and temporal questions improve the most, by 17.45 points. Both models improve in all four question categories. The smaller model gains more: the gap between the two sizes shrinks from 12.13 points before training to 1.60 points after.

\paragraph{Model family.}
MemSP also improves all four other backbones, with more conservative optimization settings for Gemma-3-4B-it and Llama-3.1-8B-Instruct (Appendix~\ref{app:reproducibility}). Gemma-3-4B-it rises from 5.11 to 30.37 and SmolLM3-3B from 8.42 to 25.46. Their low untrained scores come from writer formatting failures: the untrained writer produces a valid memory update in only 20\% of sessions for SmolLM3-3B and 1.1\% for Gemma-3-4B-it. Self-play fixes these failures without supervised warm-starting. Llama-3.1-8B-Instruct improves from 29.01 to 39.51, while Llama-3.2-3B-Instruct gains the least, from 7.99 to 11.49 at its best validation checkpoint. Training it further collapses the writer: the share of invalid writer outputs rises from 3\% to 100\% within eight training steps. A larger KL coefficient, a lower learning rate and a halved writer loss weight prevent the collapse but reach only 9.92 F1 (Appendix~\ref{app:diagnostics}).

\paragraph{Memory frameworks.}
For Mem0, we follow its official LoCoMo evaluation protocol (Appendix~\ref{app:reproducibility}). With Qwen3-8B, MemSP raises LoCoMo F1 from 36.21 to 36.64 in Mem0 and from 37.53 to 40.63 in A-MEM. These gains are much smaller than in our pipeline, likely because both frameworks write memory through their own procedures: Mem0, for example, extracts facts from every two messages without a budget or citations, whereas the MemSP writer edits a budgeted memory from a whole session at once. Transfer also varies with the backbone: in runs not shown in Table~\ref{tab:memsp_main}, Qwen3-4B gains more in Mem0, from 36.98 to 38.94, but drops from 44.73 to 32.62 in A-MEM, suggesting that the 4B checkpoint specializes more to our memory format.

\paragraph{Memory budgets.}
Under tighter memory budgets, the writer has to decide earlier what to keep or discard. We reduce the budget fraction $\beta$ from 0.40 to 0.25 and 0.18 and continue training Qwen3-8B from the 0.40 checkpoint at each target budget. Overall F1 moves from 54.75 at $\beta=0.40$ to 53.01 at $\beta=0.25$ and 49.31 at $\beta=0.18$, still 9.37 points above the untrained 8B baseline at $\beta=0.18$. Evaluating the original 0.40 checkpoint directly at lower budgets without adaptation gives 46.18 at $\beta=0.25$ and 43.43 at $\beta=0.18$. Appendix~\ref{app:budget-behavior} reports writer behavior under these budgets in separate Qwen3-4B runs.

\paragraph{Comparison with other baselines.}
Table~\ref{tab:baselines} compares MemSP with training-free and RL-trained memory methods. MemSP scores higher than every listed method on F1 and BLEU-1: the strongest baseline, Memory-R2, reaches 50.60 F1, against 53.15 for MemSP on Qwen3-4B. On LLM-as-a-Judge accuracy, MemSP reaches 78.01 on Qwen3-4B and 78.11 on Qwen3-8B, second only to Memory-R2 at 80.99. The baselines use a different backbone and test split, so this comparison is indicative rather than controlled.

\begin{figure}[t]
  \centering
  \includegraphics[width=0.95\columnwidth]{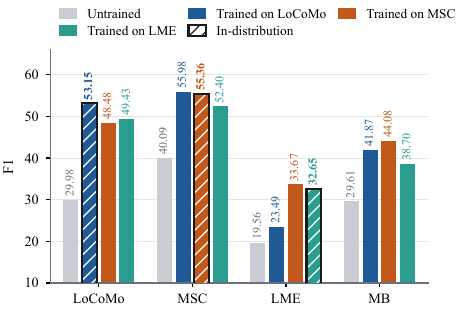}
  \caption{Generalization of MemSP on Qwen3-4B trained on different raw conversation sources. We report token-level F1 on LoCoMo, MSC-Self-Instruct (MSC), LongMemEval (LME), and MemBench (MB). Hatched bars with black outlines mark in-distribution (ID) results, i.e., a checkpoint tested on the benchmark whose raw dialogue it was trained on. All other colored bars are zero-shot, out-of-distribution (OOD) results on benchmarks unseen during training.}
  \label{fig:generalization}
\end{figure}

\subsection{Generalization Across Benchmarks and Training Data}
\label{sec:generalization}

Figure~\ref{fig:generalization} evaluates Qwen3-4B checkpoints trained on raw dialogue from one benchmark and tested on all four. The LoCoMo-trained checkpoint improves zero-shot on the other three benchmarks without seeing any target-domain dialogue or questions during training: F1 rises from 40.09 to 55.98 on MSC-Self-Instruct, from 19.56 to 23.49 on LongMemEval, and from 29.61 to 41.87 on MemBench. Qwen3-8B transfers in the same way: its LoCoMo-trained checkpoint improves zero-shot from 50.42 to 57.36 on MSC-Self-Instruct, from 23.51 to 34.11 on LongMemEval, and from 31.00 to 34.34 on MemBench.

\begin{figure}[!tb]
  \centering
  \includegraphics[width=0.95\columnwidth]{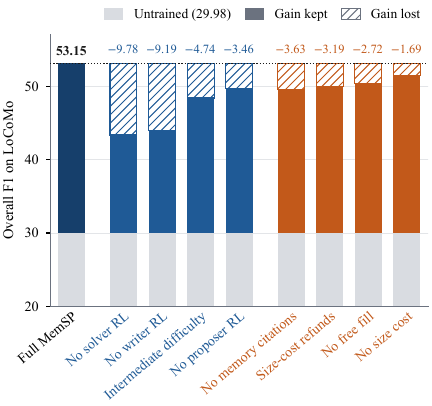}
  \caption{MemSP ablations on Qwen3-4B, measured by overall token-level F1 on the 973-question LoCoMo test split. Each column stacks the untrained base, the gain the variant keeps and the gain it loses relative to full MemSP, with the drop printed above. Blue variants change the self-play roles or proposer reward, and orange variants change the memory-writing rules. The y-axis starts at 20. Per-category scores are in Table~\ref{tab:memsp_ablations} in Appendix~\ref{app:reproducibility}.}
  \label{fig:ablations}
\end{figure}

Because MemSP uses only raw dialogue, we can also swap the training corpus. Training Qwen3-4B on raw MSC-Self-Instruct or LongMemEval dialogue alone raises held-out LoCoMo F1 from 29.98 to 48.48 and 49.43, respectively. Each of the three training sources improves Qwen3-4B on all four benchmarks, including the three it never saw during training. The MSC-trained checkpoint even scores 33.67 F1 on LongMemEval, slightly above the 32.65 of the checkpoint trained on LongMemEval itself. MemSP thus does not depend on a particular conversation corpus.

\subsection{Ablation Studies}
\label{sec:ablation}

We ablate MemSP on Qwen3-4B on the same test split (Figure~\ref{fig:ablations}), where full MemSP reaches 53.15 F1. Each variant changes one component of the reference run.

We first stop training one role at a time: the role still acts in every episode, but its parameters are not updated. Stopping the updates of the solver or the writer causes the largest drops, to 43.37 and 43.96 F1, and stopping those of the proposer lowers F1 to 49.69. Replacing the between-branch proposer reward $d(q)$ with the standard intermediate-difficulty reward $4s(1-s)$, where $s$ is the solver's success rate pooled over all branches, lowers F1 to 48.41, likely because this reward also favors questions that the solver answers equally well from every memory.

We then change the rules for writing memory. When an \textsc{Add} or \textsc{Update} may cite only turns of the current session and no longer existing memory entries, F1 drops to 49.52. Removing the size cost in Eq.~\ref{eq:writer} and keeping only the hard budget cap costs the least, lowering F1 to 51.46. Charging every stored token from the first session, without the free allowance below $f B_t$, lowers F1 to 50.43. Refunding the cost when an operation shrinks memory, by removing the outer maximum in Eq.~\ref{eq:size-cost}, lowers F1 to 49.96, below removing the cost altogether, likely because deleting and re-adding entries then pays off.

\section{Conclusion}

We presented MemSP, a self-play framework that trains a single LLM as a memory writer, question proposer, and solver using only raw multi-session dialogues, without human QA annotations or external teacher models. The three roles co-evolve: the proposer turns the conversation into questions, the solver tests what the writer kept, and the writer learns from whether the solver succeeds. MemSP improves Qwen3-4B from 29.98 to 53.15 F1 and Qwen3-8B from 42.11 to 54.75 F1 on LoCoMo, and generalizes across model families, held-out benchmarks, and memory budgets. More broadly, MemSP offers a path toward self-evolving memory agents that push their own frontier. Raw conversations accumulate continuously as agents interact with users, and MemSP turns them directly into training signal, so a memory agent can keep improving from its own interactions.

\section*{AI Use Statement}

We used LLM-based assistants to edit the text of this paper and to write plotting code for the figures. All methods, experiments, and results are our own, and the authors checked all text and figures produced with the help of these tools.

\section*{Impact Statement}

This paper presents work whose goal is to advance the field of Machine Learning. MemSP trains agents to store and recall information from long conversations. Deployed memory agents may retain personal details that users share, so practical systems should give users control over what is stored and allow stored entries to be deleted. Our experiments use existing research datasets of LLM-generated and crowdsourced dialogue; we collect no new user data.

\bibliography{example_paper}
\bibliographystyle{icml2027}

\newpage
\appendix
\onecolumn
\section{Reproducibility Details}
\label{app:reproducibility}

\paragraph{LoCoMo split.}
The standard training corpus comprises dialogue from the released conversations \texttt{conv-30} and \texttt{conv-43} and 25 additional conversations from the LoCoMo authors' initial release, which are not part of the public benchmark. The 27 streams are presented session by session, with session dates and turn identifiers. Their QA annotations are not included in the training input. The validation conversations are \texttt{conv-26} and \texttt{conv-49}. The locked test contains 973 questions from \texttt{conv-41}, \texttt{conv-42}, \texttt{conv-44}, \texttt{conv-47}, \texttt{conv-48}, and \texttt{conv-50}. The same locked test is used for the base and MemSP LoCoMo rows.

\paragraph{Main LoCoMo checkpoints.}
The Qwen3-4B reference run starts from the pretrained backbone. It saves and validates every five training steps, keeping the complete checkpoint with the highest in-loop validation question micro-F1. The row in Table~\ref{tab:memsp_main} uses its step-20 checkpoint. The Qwen3-8B row uses the step-25 checkpoint of the 0.40-budget run, continued from step 20 with a learning rate of $10^{-6}$. The 0.18 and 0.25 runs start from this step-25 checkpoint and are evaluated at step 35 under their respective budgets. All other runs, including the other backbones, the corpus-swap runs and the ablations, follow the same rule: we report the checkpoint with the highest validation F1. Section~\ref{sec:experimental-setup} describes the evaluation shared with the corresponding untrained backbones.

\paragraph{Training and retrieval settings.}
The Qwen3-4B reference launcher allocates approximately one third of proposer slots to each of single-hop, multi-hop, and temporal questions. Its proposer validity floor is $\alpha=0.30$ and its writer size-cost coefficient is $\lambda=0.05$, with a free-fill fraction of 0.75. Writer memory citations are enabled. The main LoCoMo evaluator uses BGE-large-en-v1.5, retrieves up to 36 entries per search, and uses greedy answer synthesis after retrieval. The default budget fraction is $\beta=0.40$, and the writer return uses $\gamma=0.25$. The solver issues at most three searches per question. Each step uses $K=4$ memory branches, and the solver answers each question $n=4$ times on every branch. The run uses a learning rate of $4\times10^{-6}$ and a KL coefficient of $\beta_{\mathrm{KL}}=0.01$, and trains for 25 steps. Each episode writes $H=8$ sessions, and at least 70\% of its questions concern these sessions. For Gemma-3-4B-it and Llama-3.1-8B-Instruct, we use $\beta_{\mathrm{KL}}=0.05$, a learning rate of $1.5\times10^{-6}$ and $\lambda=0.02$.
\paragraph{Memory framework evaluation.}
For Mem0 (v1.0.11), we follow its official LoCoMo evaluation protocol. Each conversation gets one memory store per speaker; in a speaker's store, that speaker's turns are added as user messages and the other speaker's turns as assistant messages. Turns are added two messages at a time, each tagged with its session date as a timestamp, and Mem0 updates the store with its native \textsc{Add}, \textsc{Update}, \textsc{Delete} and \textsc{Noop} operations. At test time, we retrieve the 10 most relevant memories from each speaker's store, prefix each with its timestamp, and answer with Mem0's official answer prompt, extended with one instruction to output only the short final answer so that token-level F1 is computed on the answer itself. For A-MEM, we use the released implementation, add each session as one note with its session date, and retrieve 10 notes per question. In both frameworks, the evaluated checkpoint serves as the LLM for every memory operation and for answering.

\paragraph{Ablation variants.}
Each variant in Table~\ref{tab:memsp_ablations} changes one component of the Qwen3-4B reference run, as described in Section~\ref{sec:ablation}.

\begin{table}[h]
  \caption{Per-category scores of the MemSP ablations on the 973-question LoCoMo test split with Qwen3-4B. Scores are token-level F1 on a 0--100 scale. $\Delta$ is the overall F1 difference from full MemSP at step 20. Intermediate difficulty replaces the between-branch proposer reward with pooled intermediate difficulty.}
  \label{tab:memsp_ablations}
  \centering
  \small
  \setlength{\tabcolsep}{4pt}
  \begin{tabular}{@{}lrrrrrr@{}}
    \toprule
    Variant & Multi-hop & Open Domain & Single Hop & Temporal & Overall & $\Delta$ \\
    \midrule
    Untrained base & 25.86 & 15.87 & 31.38 & 33.64 & 29.98 & $-23.17$ \\
    Full MemSP & 40.07 & 26.88 & 58.68 & 56.59 & 53.15 & --- \\
    \midrule
    \multicolumn{7}{l}{\emph{Self-play roles and proposer reward}} \\
    No proposer RL & 42.06 & 28.26 & 53.83 & 50.89 & 49.69 & $-3.46$ \\
    Intermediate difficulty & 41.12 & 21.80 & 50.92 & 55.25 & 48.41 & $-4.74$ \\
    No writer RL & 39.60 & 20.02 & 46.83 & 46.57 & 43.96 & $-9.19$ \\
    No solver RL & 34.62 & 21.31 & 47.14 & 46.73 & 43.37 & $-9.78$ \\
    \midrule
    \multicolumn{7}{l}{\emph{Memory-writing rules}} \\
    No memory citations & 42.21 & 19.05 & 53.66 & 52.99 & 49.52 & $-3.63$ \\
    No size cost & 42.89 & 27.08 & 54.59 & 57.11 & 51.46 & $-1.69$ \\
    No free fill & 38.50 & 27.97 & 56.05 & 51.59 & 50.43 & $-2.72$ \\
    Size-cost refunds & 41.36 & 18.92 & 54.47 & 53.68 & 49.96 & $-3.19$ \\
    \bottomrule
  \end{tabular}
\end{table}

\paragraph{Evaluation stability.}
We further evaluate the main Qwen3-4B and Qwen3-8B checkpoints with three evaluation seeds each, keeping the checkpoint fixed. The outputs are highly stable (Table~\ref{tab:memsp_stability}): the standard deviation of overall F1 stays below 1.0 point, with $53.52 \pm 0.75$ for Qwen3-4B and $53.93 \pm 0.99$ for Qwen3-8B. This variation is smaller than every ablation drop in Figure~\ref{fig:ablations}.

\begin{table}[h]
  \caption{Evaluation stability of MemSP on the 973-question LoCoMo test split. We report mean overall token F1 and sample standard deviation across evaluation seeds of each fixed checkpoint.}
  \label{tab:memsp_stability}
  \centering
  \small
  \begin{tabular}{lcc}
    \toprule
    Model and checkpoint & Seeds & F1 (mean $\pm$ SD) \\
    \midrule
    Qwen3-4B & 3 & $53.52 \pm 0.75$ \\
    Qwen3-8B & 3 & $53.93 \pm 0.99$ \\
    \bottomrule
  \end{tabular}
\end{table}

\section{Writer Behavior Under Tighter Memory Budgets}
\label{app:budget-behavior}
\begin{figure}[H]
  \centering
  \includegraphics[width=0.75\textwidth]{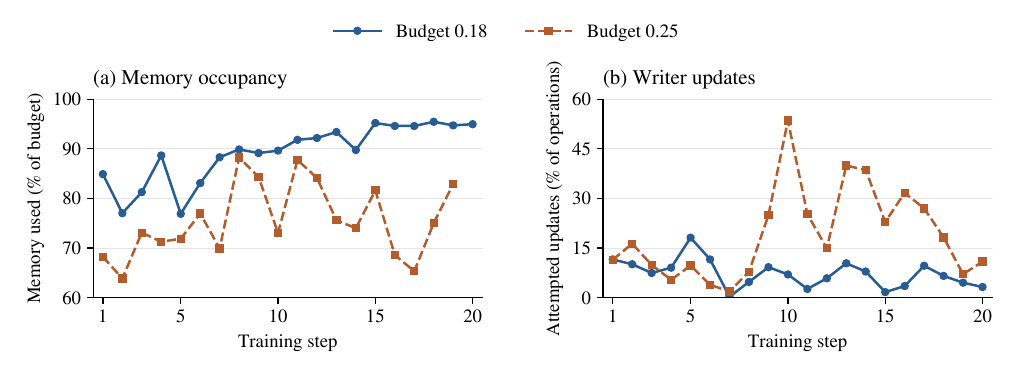}
  \caption{Writer behavior under tighter memory budgets on Qwen3-4B. (a) Memory occupancy as a percentage of the budget cap over 20 training steps. (b) Share of attempted operations that are updates. Tighter capacity ($\beta=0.18$) pins occupancy near 95\% without increasing attempted updates.}
  \label{fig:budget-writer-behavior}
\end{figure}

Figure~\ref{fig:budget-writer-behavior} tracks the memory writer in two separate Qwen3-4B runs trained at $\beta=0.18$ and $\beta=0.25$. These runs are diagnostic and use a different backbone from the Qwen3-8B budget results in Section~\ref{sec:main-results}. At $\beta=0.18$, the bank fills to about 95\% of its cap, whereas at $\beta=0.25$ it ends near 83\%. The share of attempted updates peaks at 54\% (step 10) for $\beta=0.25$ but only at 18\% (step 5) for $\beta=0.18$. Under the tighter budget, the writer therefore fills the bank but does not revise existing entries more often.

\section{Writer Collapse on Llama-3.2-3B-Instruct}
\label{app:diagnostics}
\begin{figure}[H]
  \centering
  \includegraphics[width=0.75\textwidth]{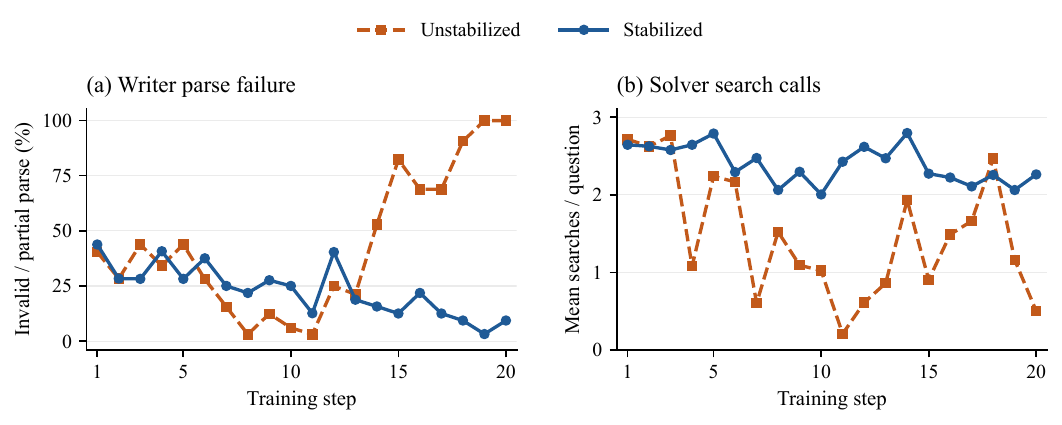}
  \caption{Writer collapse on Llama-3.2-3B-Instruct. (a) Share of invalid or partial writer outputs. (b) Mean solver search calls per question. ``Stabilized'' uses $\beta_{\mathrm{KL}}=0.05$, a learning rate of $1.5\times10^{-6}$ and a halved writer loss weight.}
  \label{fig:llama-collapse}
\end{figure}

Figure~\ref{fig:llama-collapse} shows two Llama-3.2-3B-Instruct runs. Without stabilization, the share of invalid or partial writer outputs falls to 3\% at step 11 and then rises to 100\% by step 19, and the solver's search calls per question fluctuate strongly between 0.2 and 2.7. We stabilize training by raising the KL coefficient $\beta_{\mathrm{KL}}$ to 0.05, lowering the learning rate to $1.5\times10^{-6}$, and halving the weight of the writer loss. With these changes, the invalid share is 9.3\% at step 20 and the solver issues 2.0 to 2.8 search calls per question throughout training.

\section{Prompt Templates}
\label{app:prompts}

The panels show abridged templates from our implementation. We group repeated instructions by role and show runtime inputs in braces. Bracketed ellipses mark omitted rules, demonstrations, or search results. The JSON examples retain the field names used by the parser.

\subsection{Memory writer}
The writer sees the incoming session, its budget, and a working set from the existing bank. It returns an ordered transaction. An update or deletion targets an existing memory ID, and a write cites the evidence it uses.

\begin{memspprompt}{Memory writer}{writer}
SYSTEM
Keep durable facts from the new session. Check whether each fact belongs in an
existing entry before adding another one. Preserve identifying details and
resolve relative dates against the session date. Stay within the token budget.
[... detailed update rules and examples ...]

USER
Bank status: {bank_tokens} / {budget} tokens; {room} tokens available
Retrieved working set: {memory}
New session(s): {sessions}

EXAMPLE OUTPUT
{
  "operations": [
    {
      "op": "update",
      "id": "m7",
      "text": "Omar has 3 dogs",
      "source_span_ids": ["s901:1"]
    }
  ]
}
\end{memspprompt}

\subsection{Question proposer}
All three proposer tasks use the same response fields. Single-hop and temporal prompts use the shown session. The multi-hop prompt can search other sessions and requires evidence that contributes to the answer from more than one session.

\begin{memspprompt}{Question proposal}{proposer}
SYSTEM
Write one question about a person's life that can be answered from the
conversation. Return the question, its answer, and every supporting turn ID.

  Single-hop: ask about a fact in the shown session.
  Temporal: ask about a time or duration supported by the dialogue.
  Multi-hop: search other sessions for evidence needed to answer the question.
[... type-specific rules, search turns, and worked examples ...]

USER
{asking_date_and_conversation_header}
{shown_session}

EXAMPLE OUTPUT
{
  "question": "How many dogs does Omar have?",
  "answer": "3",
  "evidence_ids": ["c1"]
}
\end{memspprompt}

\subsection{Question verification}
\label{app:prompt-verification}
These checks use separate calls of the policy. For multi-hop questions, the blind reader of the cross-check gate (Section~\ref{sec:proposer}) uses the solver prompt in Prompt~\ref{prompt:solver} with search over the raw conversation and answers without the reference. If its answers disagree with the reference, the adjudicator sees both answers and can search for evidence that settles the disagreement. Format checks, deduplication, and the programmatic parts of the type contracts run outside the prompts.

\begin{memspprompt}{Correctness and uniqueness checks}{verification}
REFERENCE CORRECTNESS
Input: {asking_date}, {question}, {reference_answer}, {dialogue_turns}
Check that the dialogue supports the reference for the named person. Interpret
relative times using the date of the turn in which they were said.
Output: <answer>CORRECT</answer> or <answer>WRONG: {reason}</answer>

ANSWER UNIQUENESS
Input: {asking_date}, {question}, {reference_answer}, {cited_turns}
Search for another answer or another event that also fits the wording.
Output: <answer>UNIQUE</answer> or <answer>AMBIGUOUS: {reason}</answer>
[... search turns and examples ...]
\end{memspprompt}

\begin{memspprompt}{Adjudication and list item support}{adjudication}
BLIND-READER ADJUDICATION
Input: {question}, {proposer_answer_A}, {cited_turns}, {reader_answer_B}
Search the conversation and decide which answer is supported. Report A, B,
SAME, BOTH, or NEITHER inside <answer> tags.

LIST ITEM SUPPORT
Input: {question}, {reference_answer}, {cited_turns_with_context}
Count the reference items, then count how many the cited turns support.
Output: <answer>items=N supported=K</answer>
[... detailed decision rules and examples ...]
\end{memspprompt}

\subsection{Memory solver}
The solver searches the written bank and answers from the evidence it retrieves. A separate synthesis turn can review the draft against the returned entries.

\begin{memspprompt}{Search and answer synthesis}{solver}
SYSTEM
Ground private facts in the retrieved entries. Use the date of the supporting
entry to resolve relative time. Return only the answer the question asks for.
[... answer rules by question type and worked examples ...]

USER
{asking_date_line}
QUESTION: {question}

SEARCH AND ANSWER
<search>{evidence_query}</search>
<information>[... retrieved memory entries ...]</information>
<answer>{short_answer}</answer>

POST-RETRIEVAL SYNTHESIS
Input: {retrieved_entries}, {draft_answer}, {question}
Keep a supported, complete draft. Correct unsupported or missing details
using the supplied evidence. Return the final answer in <answer> tags.
\end{memspprompt}

\subsection{Training answer judge}
The same policy grades the solver answer in a separate training call.

\begin{memspprompt}{Training answer grading}{judge}
SYSTEM
CORRECT: the answer conveys the same information as the reference.
PARTIAL: it omits part of the reference or adds unrequested information.
INCORRECT: it gives a different answer, abstains, or offers multiple guesses
when the question has one answer. A wrong date counts as incorrect.
[... date and list rules, decision order, and examples ...]

USER
{context}
Question: {question}
Reference answer: {gold}
Model answer: {pred}

OUTPUT
One of CORRECT, PARTIAL, or INCORRECT inside <answer> tags.
\end{memspprompt}

\subsection{Evaluation judge}
For LLM-as-a-Judge accuracy (J) in Table~\ref{tab:baselines}, we follow Memory-R2~\citep{memory-r2}: gpt-4o-mini grades each test answer against the benchmark answer at temperature 0, using the prompt below sent as a single user message, and J is the percentage labeled \texttt{CORRECT}. This judge is used only for evaluation.

\begin{memspprompt}{Evaluation answer grading}{evaljudge}
Your task is to label an answer to a question as 'CORRECT' or 'WRONG'.
You will be given:
(1) a question, (2) a gold (ground truth) answer, (3) a generated answer.
The gold answer is usually concise; the generated answer may be longer.
Be generous: if the generated answer touches on the same topic/date as
the gold, count CORRECT. Different formats for the same date (e.g. "May 7"
vs "7 May") are CORRECT.
Question: {question}
Gold answer: {gold_answer}
Generated answer: {generated_answer}
First give a one-sentence reasoning, then finish with CORRECT or WRONG. Do
NOT include both.
Return a JSON object with key "label" whose value is exactly "CORRECT"
or "WRONG".
\end{memspprompt}


\end{document}